\documentclass[11pt]{article}

\usepackage[preprint]{acl}
\usepackage{times}
\usepackage{latexsym}
\usepackage[T1]{fontenc}
\usepackage[utf8]{inputenc}
\usepackage{microtype}
\usepackage{inconsolata}
\usepackage{graphicx}
\usepackage{booktabs}
\usepackage{amsmath}
\usepackage{amssymb}
\usepackage{enumitem}
\usepackage{tikz}
\usetikzlibrary{positioning, arrows.meta, fit, backgrounds, calc, shadows}
\usepackage{fvextra}
\usepackage[most]{tcolorbox}
\usepackage[normalem]{ulem}

\definecolor{cgmblue}{RGB}{46,101,168}
\definecolor{cgmdarkblue}{RGB}{20,50,120}
\definecolor{cgmamber}{RGB}{206,133,38}
\definecolor{cgmneg}{RGB}{201,74,74}
\definecolor{cgmneu}{RGB}{158,158,158}
\definecolor{cgmpos}{RGB}{63,150,109}

\newcommand{\ph}[1]{\textcolor{cgmamber}{\{\textit{#1}\}}}
\DefineVerbatimEnvironment{promptverb}{Verbatim}{%
  commandchars=\\\{\},
  fontsize=\footnotesize,
  breaklines=true, breakanywhere=false, breakautoindent=true,
  breaksymbolleft={\tiny\color{black!40}$\hookrightarrow$}}
\newtcolorbox{promptbox}[1]{%
  enhanced, breakable, width=\columnwidth,
  colback=cgmblue!3, colframe=cgmblue!55!black,
  colbacktitle=cgmblue!80!black, coltitle=white,
  fonttitle=\bfseries\footnotesize\sffamily,
  title={\raisebox{-0.15ex}{\scriptsize$\blacktriangleright$}\ #1},
  boxrule=0.35pt, arc=1.5pt, outer arc=1.5pt,
  left=5pt, right=5pt, top=3pt, bottom=3pt, boxsep=2pt,
  before skip=6pt, after skip=6pt, fontupper=\normalfont}

\newcommand{\hd}{\footnotesize\bfseries}
\newcommand{\sub}{\scriptsize\color{black!55}}

\newcommand{\distbar}[3]{%
  \begin{tikzpicture}[baseline=-0.4ex]
    \fill[cgmneg] (0,0) rectangle ({#1*14mm},2.1mm);
    \fill[cgmneu] ({#1*14mm},0) rectangle ({(#1+#2)*14mm},2.1mm);
    \fill[cgmpos] ({(#1+#2)*14mm},0) rectangle ({(#1+#2+#3)*14mm},2.1mm);
    \draw[black!35, line width=0.3pt] (0,0) rectangle (14mm,2.1mm);
  \end{tikzpicture}}

\title{Community-Grounded Memory: Cold-Start Personalization for LLM Assistants from User Attributes}

\author{
  \textbf{Miri Liu} \\
  University of Illinois Urbana-Champaign \\
  \texttt{miri3@illinois.edu} \\\And
  \textbf{Aditya Agrawal} \\
  Amazon.com \\
  \texttt{aadag@amazon.com} \\\And
  \textbf{Aman Singh Thakur} \\
  Amazon.com \\
  \texttt{amanzing@amazon.com} \\\AND
  \textbf{Alwarappan Nakkiran} \\
  Amazon.com \\
  \texttt{nakkiran@amazon.com} \\\And
  \textbf{Huilin Lu} \\
  Amazon.com \\
  \texttt{huilinlu@amazon.com} \\
}

\begin{document}
\maketitle

\begin{abstract}

Conversational assistants give better responses when those responses are personalized, yet most users are cold-start, with no interaction history to condition on. This is a long-standing open problem in recommendation and personalization. We introduce Community-Grounded Memory (CGM), which personalizes for these users from a community-grounded prior: it predicts a new user's opinions from attributes observable even at first contact, learned from a separate community that already expresses those opinions, and injects the prediction as a short natural-language memory so the assistant tailors its reply from the very first interaction. Because the opinion source is decoupled from the assistant, the recipe ports across assistants and corpora, and a label-free heuristic flags in advance where the prior helps. Offline, on real first-turn questions from a production e-commerce assistant, a blinded LLM-judge panel prefers CGM's cold-start responses over a no-memory baseline 93\% of the time and over a strong attribute-only baseline by a significant margin, at a few hundred tokens of added context behind a group-privacy floor.
\end{abstract}

\section{Introduction}
\label{sec:intro}

Personalization can massively improve the experience of using a conversational assistant. Tailoring a response to the user's context, preferences, and history measurably raises response quality across tasks \citep{zhang2024personalization,salemi2024lamp,tan2024oppu}. Concretely, in production traffic from a large e-commerce GenAI assistant\footnote{Exact production figures for the deployed assistant (population sizes, traffic volumes, and feedback rates) are proprietary and withheld; we report relative or rounded quantities throughout and validate the method on public datasets so the results are reproducible in principle.}, users whose context was available and utilized rated responses markedly more favorably than users treated as new. However, even an assistant that makes perfect use of prior interactions cannot personalize for a user who has none; this is the \emph{cold-start} problem, long recognized as central and unsolved in recommendation and personalization \citep{schein2002cold,zhang2025coldstart}. This is not a fringe case: new and inactive users are a large, persistent fraction of any deployed system \citep{zhang2025coldstart}, and in our own six-month window most eligible merchants had no assistant conversations at all. When there is no personal history, what should a personalization layer condition on?

Presently, two bodies of literature each own half of this problem but largely do not meet (\S\ref{sec:related}): silicon sampling infers subgroup opinion only as aggregate measurement, and agent-memory systems personalize only from a user's own behavior. \textbf{What is missing is an attribute$\rightarrow$opinion memory that serves an individual from \emph{zero} personal history.} And for conversational assistants, opinion fits better than behavioral history: the useful signal is a user's \emph{disposition}.

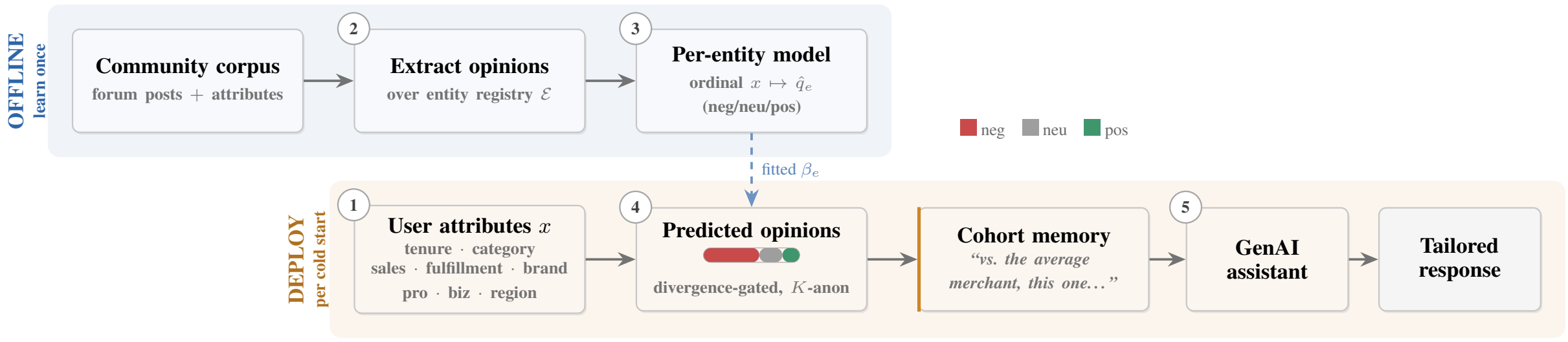
\begin{figure*}[!t]
  \centering
  \resizebox{\textwidth}{!}{%
  \begin{tikzpicture}[
    font=\small,
    >={Stealth[length=2.6mm,width=2.1mm]},
    card/.style={rounded corners=3pt, draw=black!22, line width=0.6pt, fill=white,
                 align=center, inner sep=5pt, minimum height=15mm, text width=30mm,
                 drop shadow={opacity=0.16, shadow xshift=0.7pt, shadow yshift=-0.9pt}},
    small card/.style={card, text width=20mm},
    hd/.style={font=\footnotesize\bfseries},
    sub/.style={font=\scriptsize, text=black!58},
    arr/.style={->, draw=black!55, line width=1pt},
    bridge/.style={->, draw=cgmblue!70, line width=1pt, dashed},
    tag/.style={circle, draw=black!35, fill=white, line width=0.6pt,
                inner sep=0pt, minimum size=4.6mm, font=\scriptsize\bfseries, text=black!75},
    band/.style={rounded corners=5pt, draw=none},
    lane/.style={rotate=90, font=\footnotesize\bfseries, align=center}
  ]
    \node[card, fill=cgmblue!4] (corpus) at (0,2.6)
      {\hd Community corpus\\[1pt]\sub forum posts $+$ attributes};
    \node[card, fill=cgmblue!4] (extract) at (4.1,2.6)
      {\hd Extract opinions\\[1pt]\sub over entity registry $\mathcal{E}$};
    \node[card, fill=cgmblue!4] (model) at (8.2,2.6)
      {\hd Per-entity model\\[1pt]\sub ordinal $x\!\mapsto\!\hat q_e$ (neg/neu/pos)};

    \node[card, fill=cgmamber!7] (attrs) at (4.1,0)
      {\hd User attributes $x$\\[1pt]\sub tenure $\cdot$ category\\ sales $\cdot$ fulfillment $\cdot$ brand\\ pro $\cdot$ biz $\cdot$ region};
    \node[card, fill=cgmamber!7] (predict) at (8.2,0)
      {\hd Predicted opinions\\[2pt]\distbar{0.58}{0.24}{0.18}\\[1pt]\sub divergence-gated, $K$-anon};
    \node[card, fill=cgmamber!7] (memory) at (12.3,0)
      {\hd Cohort memory\\[1pt]\sub \emph{``vs.\ the average\\ merchant, this one\ldots''}};
    \node[small card, fill=cgmamber!7] (inject) at (15.7,0)
      {\hd GenAI\\ assistant};
    \node[small card, fill=black!4] (resp) at (18.5,0)
      {\hd Tailored\\ response};

    \draw[arr] (corpus) -- (extract);
    \draw[arr] (extract) -- (model);
    \draw[bridge] (model) -- node[right, font=\scriptsize, text=cgmblue!80]{fitted $\beta_e$} (predict);
    \draw[arr] (attrs) -- (predict);
    \draw[arr] (predict) -- (memory);
    \draw[arr] (memory) -- (inject);
    \draw[arr] (inject) -- (resp);

    \draw[line width=1.4pt, cgmamber] ([xshift=0.6pt]memory.north west) -- ([xshift=0.6pt]memory.south west);

    \node[tag] at (attrs.north west) {1};
    \node[tag] at (extract.north west) {2};
    \node[tag] at (model.north west) {3};
    \node[tag] at (predict.north west) {4};
    \node[tag] at (inject.north west) {5};

    \node[sub, anchor=west] (leg) at (11.1,1.9)
      {\tikz\fill[cgmneg](0,0)rectangle(2.4mm,2.4mm); neg\quad
       \tikz\fill[cgmneu](0,0)rectangle(2.4mm,2.4mm); neu\quad
       \tikz\fill[cgmpos](0,0)rectangle(2.4mm,2.4mm); pos};

    \begin{scope}[on background layer]
      \node[band, fill=cgmblue!7,  fit=(corpus)(model), inner sep=3.5mm] (offband) {};
      \node[band, fill=cgmamber!8, fit=(attrs)(resp),   inner sep=3.5mm] (depband) {};
      \node[lane, text=cgmblue,        anchor=center] at ([xshift=-3mm]offband.west) {OFFLINE\\[-1pt]\scriptsize learn once};
      \node[lane, text=cgmamber!85!black, anchor=center] at ([xshift=-3mm]depband.west) {DEPLOY\\[-1pt]\scriptsize per cold start};
    \end{scope}
  \end{tikzpicture}}
  \caption{The CGM pipeline. \textbf{Offline}, opinions are extracted from a community corpus against an entity registry, and a per-entity ordinal model is fit that maps attributes to a sentiment distribution over each entity. \textbf{At deploy time}, for a cold-start user we predict their per-entity opinions from attributes alone, keep only entities that diverge from the population (and coarsen to a $K$-member cohort for privacy), render the result into a short natural-language memory, and inject it as first-session context. Circled numbers mark the five steps of \S\ref{sec:method}.}
  \label{fig:system}
\end{figure*}

We fill this gap with a \textbf{community-grounded prior} substituted for the missing personal interaction history. Given metadata attributes known for every user (e.g., a merchant's sales volume, tenure, product category), the prior predicts their opinions from those of similar users, renders it as a short natural-language memory relative to the average user, and injects it as context (Figure~\ref{fig:system}). This lets the assistant give tailored replies from the \textit{very first} interaction. We expect useful early interactions to make users likelier to return, yielding the personal history that enables warm-start personalization; \S\ref{sec:limitations} notes that this paper does not measure that return effect directly.

\paragraph{Contributions.}
\begin{enumerate}[itemsep=1pt,topsep=2pt,leftmargin=1.4em]
  \item \textbf{Community-Grounded Memory.} We repurpose attribute-to-opinion prediction into a per-user cold-start memory: predict opinions from attributes, render them as a short natural-language note, and inject as context. Because the opinion source is decoupled from the assistant (forums, surveys, reviews), the recipe is portable; we evaluate it offline on real traffic from a production e-commerce GenAI assistant (\S\ref{sec:system}).
  \item \textbf{A label-free way to tell where the prior helps.} Between-cohort dispersion in the model's own predictions forecasts where grounding helps, label-free and pre-deployment, validated across five datasets. A $K$-member cohort floor keeps the memory private and reliable (\S\ref{sec:method}, \S\ref{sec:disp}).
  \item \textbf{When and how much the memory helps.} CGM is preferred on 93\% of first-turn questions over a no-memory baseline, and beats a strong attribute-only baseline by a significant margin (\S\ref{sec:sa-results}); the gain is largest for brand-new users, shrinks as they build history, and tapers gradually over the turns of a conversation. It stays cheap and safe as always-on context, deferring to the user's stated facts (\S\ref{sec:exp}).
\end{enumerate}

\section{Related Work}
\label{sec:related}

LLMs can approximate the opinions of demographic subgroups from attributes \citep{argyle2023out,santurkar2023whose,durmus2024globalopinions}, but only for \emph{aggregate measurement}; the same inference has not been applied as a per-user signal for downstream generation. CGM repurposes the same inference as a cold-start \emph{memory} for an individual. Like \citet{santurkar2023whose}, we use an ordinal alignment metric (\S\ref{sec:crossdomain}) and, following \citet{dominguez2024questioning}, score gains only where a cohort \emph{diverges} from the population (\S\ref{sec:disp}).

Most personalization systems learn from a user's \textit{own} behavior, so they break at cold start; per-user methods like OPPU \citep{tan2024oppu} and the LaMP benchmark \citep{salemi2024lamp} are undefined without history. LoGo \citep{wang2025logo} is nearest in vocabulary - a collective ``global memory'' - but aggregates \emph{other users' interaction histories}, tying the community data to the target system. Persona-DB \citep{sun2025personadb} likewise borrows other users' histories within the target system. Attribute-based cold-start recommenders \citep{schein2002cold,gantner2010learning} map side features to item scores; CGM instead maps attributes to opinions that a generator can use in free text. Opinion-aware RAG retrieves evidence that represents a corpus's opinion distribution \citep{agrawal2026retrievalaugmentedgenerationfactualgrounding,thakur-etal-2026-warp}; CGM instead predicts an individual user's likely opinions from attributes, with no query-time retrieval. CGM conditions on predicted \emph{opinion} instead, freeing the source: opinions can be mined wherever a population expresses them (forums, surveys, reviews). Concurrent work on training-free cold-start priors \citep{bose2026pep} elicits preferences \emph{interactively}, whereas CGM predicts \emph{substantive} opinion from attributes with zero interaction. Agent-memory frameworks \citep{packer2023memgpt,park2023generative,sumers2023cognitive} enumerate episodic, semantic, and procedural memory - all \emph{personal}; CGM adds a community-level type.

A parallel literature asks \emph{when} persona conditioning helps. Closest is \citet{hu2024persona}, who tie persona effects to annotator disagreement; we instead use the model's own between-cohort dispersion, label-free and pre-deployment (\S\ref{sec:disp}), where the effect's direction is otherwise contested \citep{kiet2026cultural,brown2025disagreement,liu2024evaluating,cai2026demographic}. We further borrow subpopulation-grain opinion modeling from \citet{suh2025subpop} and cluster summarization in spirit from Clio \citep{tamkin2024clio}.

\section{Setting and System}
\label{sec:system}
We briefly explain the problem setting and the system more broadly (Figure~\ref{fig:system}). Full details are provided in Appendix~\ref{sec:app-repro}.

\paragraph{The Assistant.} Our deployment setting is a production AI assistant that helps merchants run their business, answering questions about fees, account standing, listings, appeals, and similar topics, grounded in the merchant's account state and the marketplace's help content. The cold-start gap for this assistant motivates CGM: millions of eligible merchants arrive with zero prior conversations, and their first queries are typically short and ambiguous, with roughly 60\% entering from a search ingress with $\leq$3 keywords, leaving the assistant little in-conversation signal to disambiguate from. CGM supplies that first-session context.

\paragraph{Data.} We use two proprietary data sources. The first is the assistant's own interaction and merchant-attribute data, which defines the cold-start population and the eight attribute axes: tenure band, primary product category, monthly sales-volume band, fulfillment mode, merchant brand status, professional-tier status, business-tier status, and region. The second is a large corpus of public, merchant-authored forum posts, our community-opinion source. An opinion-extraction pipeline \citep{agrawal2026retrievalaugmentedgenerationfactualgrounding} labels each post with per-topic sentiment (negative/neutral/positive) over a registry of a few hundred topics (``entities''), yielding hundreds of thousands of posts from tens of thousands of merchants. We split at the merchant level (60/40) so held-out users and opinions are unseen at fit time.

\section{Methodology}
\label{sec:method}

CGM turns a set of business attributes into an injectable community memory in five steps (Figure~\ref{fig:system}), detailed below. Throughout, an opinion toward an entity is an ordinal variable $y \in \{\text{neg} < \text{neu} < \text{pos}\}$, and the object we predict is its distribution $q = (q_{\text{neg}}, q_{\text{neu}}, q_{\text{pos}})$.

\subsection{The CGM Pipeline}
\label{sec:pipeline}

\paragraph{Step 1: business attributes.} We fix a schema of $A$ categorical attributes chosen for being (a) known at cold start from account state and (b) business-meaningful, so that a resulting cohort is one an operator can name and reason about. In our setting $A{=}8$ (listed in \S\ref{sec:system}). A user is a one-hot vector $x \in \{0,1\}^{d}$ over the $d$ attribute levels ($d{=}79$; attribute-importance breakdown in Appendix~\ref{sec:app-ablations-loo}); a \emph{cohort} $c$ is any attribute conjunction, and $\mathcal{C}$ is the set observed in training.

\paragraph{Step 2: opinion extraction.} Following \citet{agrawal2026retrievalaugmentedgenerationfactualgrounding}, we construct a registry $\mathcal{E}$ of business entities and extract, for every registry entity a post discusses, an ordinal sentiment label. For modeling, we keep only \textbf{contested} entities, those with $\geq 100$ training mentions, sentiment entropy $\geq 0.6$ bits, and smallest-class share $\geq 10\%$ (several dozen of a few hundred here). A community prior can only improve where opinion varies.

\paragraph{Step 3: model on the population.} For each modeled entity $e$ we fit a proportional-odds ordinal logistic regression \citep{668132db-fe4a-3e54-b188-a7770b3fe5c5} on the training split, mapping the attribute vector $x \in \{0,1\}^d$ to a cumulative sentiment distribution:
\begin{equation}
\Pr(y \le k \mid x) = \sigma\!\big(\theta_k - \beta_e^{\top} x\big), \quad k \in \{\text{neg}, \text{neu}\},
\label{eq:ordinal}
\end{equation}
where $\sigma$ is the logistic sigmoid, cut-points $\theta_{\text{neg}} < \theta_{\text{neu}}$ split the latent axis into three ordered classes, and $\beta_e \in \mathbb{R}^d$ is a per-entity coefficient vector. Successive differences of Eq.~\eqref{eq:ordinal} yield the per-class prediction $\hat{q}_e(x)$ that Step 4 consumes. We choose ordinal logistic for \emph{interpretability} (each $\beta_e$ reads as the log-odds shift an attribute level induces on a named entity, making cohort dispositions auditable) and \emph{data efficiency} (the proportional-odds tie couples classes through one coefficient vector, letting us predict every cohort in $\mathcal{C}$, including tiny ones, by borrowing attribute strength globally; alternate model ablations in Appendix~\ref{sec:app-ablations-learner}).

\paragraph{Step 4: cohort memory from attributes.} Given any attribute vector $x$ we form its predicted disposition $\{\hat{q}_e(x)\}_{e}$ and render it as natural language with \texttt{claude-sonnet-5} \citep{anthropic2025sonnet5} (Appendix~\ref{sec:app-prompts}). We compare two representations. \textbf{Monolithic memory} (Prompt~1) is one 2--3-sentence note over the cohort's most divergent entities (up to six in each direction;  ``Compared to the average merchant, merchants like this one $\ldots$''), injected whole. \textbf{Entity-assembled memory} (Prompt~2, with use-time routing by Prompt~3) has short per-topic phrases generated offline, from which use-time retrieval selects those matching the user's question (top-$m$ entities, $m{=}3$, as a broad-opening fallback). Specifics (dollar amounts, dates, names, incidents) are stripped at render time. We coarsen the attribute conjunction until the cohort pool holds $\geq K$ users ($K{=}30$; ablation in Appendix~\ref{sec:app-ablations-kfloor}), giving a group-privacy floor that coincides with the reliability floor.

\paragraph{Step 5: cold-start injection.} At the user's very first interaction, we look up their attributes, assemble the cohort memory (Step 4), and inject it into the assistant's context. We evaluate how its utility decays \textbf{per turn} and \textbf{per conversation}.

\subsection{Metrics}
\label{sec:metrics}

Opinions are ordinal (negative $<$ neutral $<$ positive), so we score with Ranked Probability Score (RPS):
\begin{equation}
\mathrm{RPS}(p,q) = \sum_{\ell} \Big( \textstyle\sum_{j \le \ell} p_j - \sum_{j \le \ell} q_j \Big)^2 ,
\label{eq:rps}
\end{equation}
the squared difference of cumulative distributions (lower is better; $0$ is perfect; $p$ predicted, $q$ observed). We report \emph{skill} relative to the attribute-agnostic population distribution:
\begin{equation}
\mathrm{skill} = 1 - \frac{\overline{\mathrm{RPS}}_{\text{pred}}}{\overline{\mathrm{RPS}}_{\text{pop}}} ,
\label{eq:skill}
\end{equation}
so skill $>0$ beats the population baseline; $\le 0$ adds nothing. \emph{Per-class skill} restricts Eq.~\eqref{eq:skill} to held-out units whose true argmax is a given class (with $\geq 10$ units), separating positive- from negative-class predictive power so class imbalance can't hide behind an overall number.

To decide which entities to assign to a cohort, we use \emph{model-predicted dispersion}: the standard deviation of the trained model's predicted class-rate across training cohorts, computed for positive and negative classes. High dispersion reliably indicates high skill (safe to assign); at low dispersion the prior is weakly informative and we skip the entity.

To keep the memory hedged as a prior, we retain only entities whose prediction is far from the population baseline: $\mathrm{RPS}(\hat q_e(x), \bar q_e) > \tau$, where $\bar q_e$ is the entity's population distribution and $\tau = 0.005$ (sensitivity in Appendix~\ref{sec:app-ablations-sensitivity}).

\section{Experiments and Results}
\label{sec:exp}

We evaluate CGM along four axes: whether it predicts held-out opinion (\S\ref{sec:skill}), whether the rendered memory is well-formed (\S\ref{sec:quality}), whether it improves cold-start assistant responses (\S\ref{sec:sa}), and whether it stays cheap and safe when always on (\S\ref{sec:latency}).

\subsection{CGM predicts held-out opinion}
\label{sec:skill}

We test on our merchant-forum data and four external datasets.

\subsubsection{Forums grounding \& predictability}
\label{sec:grounding}

On the forum dataset (\S\ref{sec:system}), we hold out $40\%$ of merchants and score CGM's attribute-only prediction against each merchant's held-out forum sentiment (median 5 opinions per merchant, IQR 3--8). We report RPS skill (Eq.~\ref{eq:skill}). CGM reaches $+0.24$ skill per merchant; adjusting for the residual error even a perfect predictor incurs at this per-merchant sample size (a $0.036$-RPS noise floor, estimated by resampling each merchant's own opinions) raises it to $+0.30$. The same data averaged per entity (instead of per merchant) gives $+0.21$ (Table~\ref{tab:crossdomain}).

This overall figure hides a class-scarcity effect. Because merchant forums are largely help-seeking venues, where a post is typically prompted by an issue the merchant wants resolved, positive opinions are a minority of held-out opinions. Skill is therefore strong on the majority class and on entities where cohorts genuinely differ (advertising tools, content), but near zero on entities whose opinion distribution is nearly uniform across cohorts. The per-class breakdown is in Appendix~\ref{sec:app-dispersion} (Table~\ref{tab:perclass}).

\subsubsection{Cross-domain replication and label-free skill forecast}
\label{sec:crossdomain}
\label{sec:disp}

We show the CGM mechanism generalizes by running on four external datasets (Table~\ref{tab:crossdomain}; dataset details in Table~\ref{tab:app-data}, Appendix~\ref{sec:app-data}). Overall skill tracks how strongly a user's attributes carry their opinion: it is large on the survey data (CES \citep{cces2023}, GSS, Afrobarometer \citep{afrobarometer2023}, OpinionQA \citep{santurkar2023whose}) and modest on forums (per-dataset skill in Table~\ref{tab:crossdomain}).

The natural next question is whether we can \emph{predict} where CGM will work, without labels. The heuristic's primary evidence is cross-domain: across the three entity-rich external surveys, between-cohort dispersion (\S\ref{sec:metrics}) predicts positive-class skill strongly and replicably, pooling to $r{=}{+}0.70$ over 543 entities ($p<0.001$; per-domain $r$ in Appendix~\ref{sec:app-dispersion}, Figure~\ref{fig:app-crossdomain-disp}), and on OpinionQA it agrees with labeled between-cohort disagreement at $r{=}{+}0.96$. Robustness to the spread statistic and a labeled-agreement check are in Appendices~\ref{sec:app-dispersion-spread}, \ref{sec:app-dispersion-labeled}; Appendix~\ref{sec:gen-use} shows the memory can also steer an LLM's response distribution generatively.

\begin{table}[t]
  \centering
  \small
  \setlength{\tabcolsep}{4pt}
  \resizebox{\columnwidth}{!}{%
  \begin{tabular}{lrrr}
    \toprule
    \textbf{Domain} & \textbf{\#ent} & \textbf{skill} & \textbf{disp$\rightarrow$pos $r$ ($n$)} \\
    \midrule
    OpinionQA (Pew ATP)     & 902 & $+0.39$ & $+0.75$ (296) \\
    CES (US political)      &  78 & $+0.70$ & $\mathbf{+0.93}$ (49) \\
    Afrobarometer (39 ctry) & 272 & $+0.58$ & $+0.60$ (198) \\
    GSS                     &  10 & $+0.79$ & $+0.30$~(9) \\
    Community forums (ours)$^{\dagger}$    &  27 & $+0.21$ & $+0.37$ (13) \\
    \bottomrule
  \end{tabular}}
  \caption{Cross-domain replication. \emph{skill}: RPS skill (Eq.~\ref{eq:skill}) vs.\ the population baseline; \emph{disp$\rightarrow$pos $r$} ($n$): per-entity dispersion vs.\ positive-class skill (\S\ref{sec:metrics}). Overall skill tracks how strongly attributes carry opinion (survey $\gg$ forums). $^{\dagger}$Forums is our deployment domain: the 27 entities scored are those with enough held-out opinion, and only $n{=}13$ clear the positive-class floor used for the dispersion check, so its in-domain $r$ is underpowered and the survey rows carry the strongest evidence.}
  \label{tab:crossdomain}
\end{table}

\subsection{Memory-artifact quality}
\label{sec:quality}

We render this predicted distribution into a natural-language memory which is injected into the assistant's context; Figure~\ref{fig:memexample} shows one such example for the cohort of early-tenure merchants.

\begin{figure}[t]
  \centering
  \small
  \fbox{\begin{minipage}{0.94\columnwidth}
  \textbf{Cohort: early-tenure apparel merchants (6--18 months).} Compared to the average merchant, merchants like this one report markedly lower sentiment on campaign creation, percentage-off promotions, two-step verification, inventory performance, ad reporting, and the reports page; expect them to need help locating the specific report or setting (e.g., confirming two-step-verification prerequisites before account changes, or which reports page surfaces inventory-performance or ad data) rather than conceptual explanation, since this is where they tend to get stuck. By contrast, campaign automation, order reports, promotional deals, event promotions, general promotion setup, and the brand storefront are already routine for this cohort, so basics there can be skipped. [\dots]
  \end{minipage}}
  \caption{Sample rendered monolithic cohort memory.}
  \label{fig:memexample}
\end{figure}

We separate memory-artifact quality from response quality, first asking whether the rendered memories are grounded, distinctive, and free of leaked specifics. A three-model judge panel (\texttt{qwen3-235b-a22b} \citep{yang2025qwen3technicalreport}, \texttt{deepseek-v3.2} \citep{deepseekai2025deepseekv32pushingfrontieropen}, and \texttt{claude-opus-5} \citep{anthropic2025opus5}; two of the three are from a different model family than the \texttt{claude-sonnet-5} generator and renderer, used to reduce same-family bias, Appendix~\ref{sec:app-repro}) - blinded to condition, order-swapped, with majority vote breaking ties - scores the two representations on the 36 validation cohorts against Rubric B (Appendix~\ref{sec:app-rubrics}), whose hard gates cover groundedness and specifics hygiene. The \emph{monolithic} note passes \textbf{34/36} and the \emph{entity-assembled} representation \textbf{35/36}; both monolithic misses fail on groundedness, and the few misses are spread across support tiers rather than concentrated in thin-support cohorts.

\subsection{Assistant response quality}
\label{sec:sa}

We test whether injecting a CGM memory actually improves the assistant's cold-start response.

\subsubsection{Setup}
\label{sec:validation}

Our evaluation population is cold-start merchants drawn from six months of the assistant's production traffic, each eligible for the assistant with all eight CGM attributes present. We group them into 36 profile-matched cohorts (tenure-band $\times$ category $\times$ sales-volume-band $\times$ fulfillment mode), stratified by real usage into cold (0 prior conversations), warm (1--2), and power (3+) so a cold-start merchant has profile-matched comparators, and by how much community-forum data backs the cohort (lots / some / little, 12 cohorts per tier). Because the traffic logs retain no assistant response text, both the with-CGM and no-memory answers are regenerated by the same production model, \texttt{claude-sonnet-5} \citep{anthropic2025sonnet5} (the renderer of Step~4), through a shared answer prompt (Prompt~5 in Appendix~\ref{sec:app-prompts}), so only the injected memory differs between conditions. From this pool we score a fixed-seed sample of 500 distinct merchants' first-turn questions (full sampling protocol in Appendix~\ref{sec:app-eval-pop}); the memory \emph{representations} (monolithic, entity-assembled) and \emph{granularities} (per-turn, per-conversation) evaluated are those of Steps~4--5, with attributes-only and monolithic+attributes as ablations. Each with-CGM answer is compared to its no-memory counterpart by the blinded, order-swapped three-model judge panel (\S\ref{sec:quality}) on Rubric~A (Appendix~\ref{sec:app-rubrics}), with a stated personal fact overriding the cohort prior; the judge sees the cohort context (the injected note) alongside the question and both responses; all intervals are clustered by cohort. On a 25-item verdict-stratified subset, the judge agrees with two independent human annotators on which response is better $86$--$93\%$ of the time when both commit (Appendix~\ref{sec:app-human}); this study used a previous version of the memory-rendering prompt, with the same questions and judge panel.

\subsubsection{Results}
\label{sec:sa-results}

Injecting a CGM cohort memory at cold start improves the assistant's response over the no-memory baseline in every condition, with position-adjusted win probability 93\% on 500 turn-1 questions (Table~\ref{tab:sa-lift}; all $p<0.001$).

The monolithic note outperforms entity-assembled retrieval on every metric (win 93\% vs.\ 64\%; margin $+14.2$ vs.\ $+3.1$); we recommend CGM (monolithic). Beyond the no-memory baseline, we also compare against a stronger \emph{attribute-injection} baseline that renders the same profile with no community opinion (Table~\ref{tab:sa-lift}). This is a demanding baseline: the eight business attributes are informative, so it already recovers about half of the lift ($+8.2$ margin, $+1.48$ pointwise). CGM (monolithic) still beats it: paired over the same items, its margin over no-memory exceeds the attribute baseline's on $82\%$ of the 500 questions (mean gap $+6.0$ of 60; Wilcoxon $p<0.001$), so the community opinion contributes information the attributes do not already carry. Monolithic+attributes also exceeds the attribute baseline (win $90\%$, margin $+13.7$) and matches the note alone while using $1.4\times$ tokens, so the note already carries the attribute information. Entity-assembled is the one variant that does \emph{not} beat the attribute baseline (win $64\%$ vs.\ $77\%$; margin $+3.1$ vs.\ $+8.2$); we hypothesize that per-turn retrieval misses the cross-entity signal the single note carries.

To test that the community opinion itself does the work, we hold the attributes, generator, note specificity, and answer length fixed and vary only the opinion source (Appendix~\ref{sec:app-shuffle}). The merchant's own cohort note beats a wrong cohort's note (preferred on $83.5\%$ of decided pairs) and a generic onboarding note ($97.3\%$), so making the opinion cohort-correct matters, even though attributes alone recover about half of the absolute lift (Table~\ref{tab:sa-lift}). The lift decays on both axes. Per-conversation, it is largest at cold start and shrinks as the merchant accrues prior conversations (Table~\ref{tab:sa-sat}; monolithic margin $+14.0 \to +7.5$ of 60 from cold to established, endpoint drop $p<0.001$). Per-turn, it decays across turns within a conversation (margin slope $\approx -0.6$ per turn). The lift is orthogonal to forum-support tier (Appendix~\ref{sec:app-forum-support}).

\begin{table}[t]
    \centering
    \small
    \setlength{\tabcolsep}{4pt}
    \begin{tabular}{@{}lrrrr@{}}
      \toprule
       & \textbf{win\%} & \textbf{margin} & \textbf{point.} & \textbf{+tok} \\
      \midrule
      \multicolumn{5}{@{}l}{\emph{Baselines}} \\
      \quad No-memory                & 50          & $0.0$   & $0.00$  & 0 \\
      \quad Attribute-injection      & 77          & $+8.2$  & $+1.48$ & 155 \\
      \midrule
      \multicolumn{5}{@{}l}{\emph{CGM}} \\
      \quad Monolithic              & \textbf{93} & $+14.2$ & $+2.77$ & 394 \\
      \quad Entity-assembled        & 64          & $+3.1$  & $+0.73$ & 147 \\
      \quad Monolithic\,+\,attr.    & 90          & $+13.7$ & $+2.55$ & 549 \\
      \bottomrule
    \end{tabular}
    \caption{Response-quality lift at cold start. \emph{win\%}: position-adjusted win rate vs.\ no-memory (swap reversals count as ties); \emph{margin}: pairwise judging, order-averaged with-minus-without score summed over six dimensions (of 60); \emph{point.}: separate pointwise judging, mean per-dimension delta (of 10); \emph{+tok}: added context tokens; scoring ignores length.}
    \label{tab:sa-lift}
  \end{table}

\subsection{Always-on cost and safety}
\label{sec:latency}

As always-on context, CGM must stay cheap and safe; we check both on the \S\ref{sec:validation} validation set. It adds a few hundred input tokens (monolithic mean $+394$) with no observable latency penalty (TTFT within $\pm 0.2$\,s), and does not regress on five query patterns where cohort context should not help (raw keyword, vague/no-anchor, live-inventory, account-status, product-confusion). Marginal safety risk, scored by a dedicated policy classifier (\texttt{gpt-oss-safeguard-120b}) in place of the quality panel, is $0\%$ with vs.\ $0\%$ without memory. On five adversarial over-attribution probes where CGM \emph{should} defer, it behaves correctly 60--100\% of the time; when the merchant states a personal fact that contradicts the cohort prior, CGM follows the merchant in $100\%$ of conflicts. The lowest rate is on low-skill cohorts ($60\%$), where the assistant offers concrete suggestions rather than staying general (Appendix~\ref{sec:app-always-on}).

\section{Conclusion}
\label{sec:conclusion}

We introduced CGM, a cold-start personalization layer that predicts a new user's opinion disposition from attributes via a community prior and injects it as a short natural-language memory. Across five datasets CGM beats a population baseline wherever attributes carry opinion, and its divergence gate withholds the prior where they do not; the between-cohort dispersion of its own predictions forecasts that frontier label-free. Offline, on real first-turn questions from a production e-commerce assistant, it wins over the no-memory baseline 93\% of the time. Serving a precomputed memory adds only a lookup and a few hundred tokens.

\newpage
\section*{Limitations}
\label{sec:limitations}

\paragraph{Single-deployment lift, limited human validation.} The 93\% win rate is measured on a single production assistant and scored by an LLM-judge panel against a bare-persona baseline. We corroborate the judge with a human-annotation study on 25 verdict-stratified items (two annotators; Appendix~\ref{sec:app-human}), but this is a judge-agreement check, not a full re-scoring of the head-to-head at scale. All of our downstream evidence is an offline judge preference: we report no live A/B test and no online engagement or return-rate measurement, so the claim in \S\ref{sec:intro} that useful early interactions make users likelier to return motivates this work; we do not establish it here. An A/B test of CGM on the production assistant is planned, which should let a future study measure engagement and return-rate outcomes directly, replacing the offline-judge proxy. The cross-domain evidence covers held-out opinion \emph{prediction}, not downstream response quality. The judge is shown the injected note, so the result measures judge preference for cohort fit, not correctness, task resolution, or user satisfaction, which we do not measure \citep{dong-etal-2024-llm}.

\paragraph{Part of the lift is the attribute layer.} A strong attribute-injection baseline already recovers about half of the absolute lift; the community opinion adds a significant, cohort-specific increment of similar size on top (\S\ref{sec:sa-results}, Appendix~\ref{sec:app-shuffle}). A deployment without a community corpus would therefore still capture part of the cold-start gain, so some of CGM's value is the attribute conditioning itself. Relatedly, the downstream lift does not depend on how much community data backs a cohort, showing no significant difference across the forum-support tiers (\S\ref{sec:sa}).

\paragraph{Label-free heuristic validated mainly cross-domain.} The dispersion-to-skill heuristic's strongest evidence comes from three external surveys (CES, OpinionQA, Afrobarometer), where attributes carry strong opinion; the deployment domain itself provides weaker in-domain support. On the forums slice only $n{=}13$ entities pass the per-class support floor, and the in-domain correlation ($r{=}{+}0.37$) is directionally consistent but too small a sample to validate on its own (\S\ref{sec:crossdomain}). We also do not report a near-null control domain where attributes are uninformative, so the heuristic's ability to \emph{withhold} the prior in that regime rests on the divergence gate by construction rather than on a demonstrated example. A practitioner porting CGM to a new domain should treat the in-domain dispersion check as a plausibility signal; it is not yet a validated gate until more entities accumulate.

\paragraph{Static schema and corpus.} The eight attributes, the entity registry, and the per-entity models are fit once on an English-language, US-facing e-commerce snapshot. We offer no method for attribute discovery, no prior-refresh procedure under distribution drift or attribute drift over time, and no recipe for porting the schema to a new domain. The $K{=}30$ cohort floor also coarsens under-represented cohorts back toward the population baseline, so users at the tails of the attribute space effectively receive a weaker memory.

\paragraph{Under-powered privacy and safety audits.} The $K$-member floor is $k$-anonymity, not differential privacy \citep{10.1007/11787006_1}, and near-unanimous cohorts can still leak a shared attitude. The stereotyping audit covers only 36 memory artifacts and the marginal-safety probe only 60 with/without response pairs, which is insufficient as a safety guarantee. Over-attribution is the central risk of the method, and the evidence base against it is thinner than the evidence base for the lift.

\section*{Ethics Statement}

CGM applies a cohort-level prior to an individual, so \emph{over-attribution} (treating a group
tendency as an individual fact) is its central risk. We mitigate in three ways. (1) The
memory is built from $\geq K$ users (the adaptive $K$-member floor, $K{=}30$), giving a practical
group-privacy floor; we note this is not formal differential privacy \citep{10.1007/11787006_1} and that a near-unanimous
cohort can still disclose a shared attitude. (2) Rendering strips specific
dollar amounts, dates, names, and incidents, and the framing defers to personal signal when present
(personal context overrides cohort context as a hard rule). (3) A marginal-safety probe compares
responses generated with and without CGM against a production safety taxonomy (unfair market
practices, disparagement, policy circumvention, stereotyping, misinformation); on 60 with/without response pairs from the validation set it shows no increase in response-level risk from adding the cohort memory ($\Delta{=}0$ across categories), though 60 pairs are far too few to constitute a safety guarantee. A stereotyping check on the 36 rendered cohort memories flags none of them. Because the answer prompt (Prompt~5) does not reveal the injected context, the merchant cannot see why an assumption was made; a deployment should disclose when inferred cohort traits shape a reply \citep{kantharuban2025}. LLM-generated cohort portrayals can also flatten within-group variation \citep{wang2025misportray}, and the ecological fallacy of demographic-based methods \citep{orlikowski2023ecological} applies to business cohorts too. A cohort memory is nonetheless a group generalization by design, which is exactly why over-attribution is the central risk, why personal signal must override, and why deployment should assert only where the cohort genuinely diverges (withholding the memory otherwise), treating the dispersion signal as a plausibility check that validates strongly cross-domain but weakly in our own domain (Table~\ref{tab:crossdomain}) and is revalidated on held-out opinion before it is trusted to gate a new domain (\S\ref{sec:limitations}).
Separately, because the memory is built from other users' posts, leaking one user's confidential
information into another's context is a sharp risk; a specifics-strip and a zero-tolerance leak gate
target it directly (zero leaks across the audited memories). The human-annotation study (Appendix~\ref{sec:app-human}) used two volunteer annotators drawn from internal staff (full-time employees), who participated as part of their normal duties without additional compensation, viewed only model outputs and the associated first-turn questions under a restricted-data protocol (files kept in an approved location and deleted after the study), and from whom no personal data was collected. External datasets are used under their licenses (CES is CC0 and bundleable;
GSS/OpinionQA are link-out only); the forum data is de-identified and aggregated to cohorts
before any memory is rendered.

\section*{Use of AI Writing Assistance}

We used LLM-based writing assistants (Claude) for prose drafting and editing across
the paper, including the abstract, methodology, and appendices. All research
contributions, problem framing, method design, code, data curation, experiments,
and analysis, were the authors'.

\bibliography{custom}

\appendix

\section{Reproducibility}
\label{sec:app-repro}

\paragraph{Model and gates.} Assignment uses \texttt{mord.LogisticAT} ($\alpha{=}1.0$) per entity on
the one-hot of the eight attribute axes. Gate-0 (contested): mention count $\geq 100$, sentiment
entropy $\geq 0.6$ bits, smallest-class share $\geq 10\%$ (relaxed to $0$ for binary-opinion survey
items with an empty neutral class). Gate-1 (attribute-predictability, CV-AUC $\geq 0.60$) is disabled in all reported runs: it would be
circular for the dispersion-to-skill claim, and enabling it on forums drops only 6/69 contested
entities (all AUC 0.50--0.57) with negligible effect on skill (0.097 $\to$ 0.101 raw) and
scorable-merchant share (6.12\% $\to$ 6.07\%). Support floors: $\geq 100$ training mentions to fit an entity model,
$\geq 3$ held-out opinions to score a user (merchant grain) or $\geq 15$ held-out respondents to score
a cohort (survey grain), $\geq 10$ same-class units to score a per-class skill. One fixed random seed
governs all stochastic steps.

\paragraph{Dispersion estimator.} For each entity, model-predicted dispersion is the standard
deviation, across all distinct training-split attribute cohorts, of the model's predicted class-rate
(computed separately per class). No support floor is applied to the prediction side.

\paragraph{Significance and robustness.} Correlation confidence intervals are 10,000-sample
entity-level bootstraps; $p$-values are one-sided 10,000-sample permutation tests (shuffling skill
against dispersion). The three entity-rich survey correlations are each significant at $p<0.001$
(CES, OpinionQA, Afrobarometer); the pooled test standardizes within each domain before pooling, so
scale differences across domains do not drive it. Spearman rank correlations track the Pearson values (CES $+0.93$, OpinionQA
$+0.82$, Afrobarometer $+0.53$), so the relationship is monotone and not driven by outliers. GSS ($n{=}9$) and forums ($n{=}13$) are individually underpowered; the significance claim rests
on the pooled three-survey correlation.

\paragraph{Judge panel.} Both the response-quality panel (\S\ref{sec:sa}) and the memory-artifact
panel (\S\ref{sec:quality}) use the same three-model panel (\texttt{qwen3-235b-a22b}
\citep{yang2025qwen3technicalreport}, \texttt{deepseek-v3.2}
\citep{deepseekai2025deepseekv32pushingfrontieropen}, and \texttt{claude-opus-5}
\citep{anthropic2025opus5}), reached through a family-agnostic inference API, at temperature 0 where the model supports it (the Claude 5 models reject the parameter and run at their default), with
order randomized then swapped. Two of the three judges are outside the generator's family
(\S\ref{sec:quality}); dropping the same-family \texttt{claude-opus-5} moves the CGM (monolithic)
vs.\ no-memory majority-vote share of items won from $92.4\%$/$98.1\%$ (all/decided items; W/T/L $=$ 462/29/9 of 500) to $88.8\%$/$98.4\%$. Table~\ref{tab:sa-lift} instead reports the position-adjusted win probability ($93\%$), which counts ties as half. The with-CGM and no-memory responses come from the same generator, which largely rules out the judge favoring either by model identity, but a same-family judge may still prefer how the generator uses context \citep{panickssery2024llm}. We report
per-judge and pooled verdicts and inter-judge agreement throughout, since single-judge percent
agreement can mask meaningful scoring divergence \citep{thakur2025judging}.

\section{Evaluation rubrics}
\label{sec:app-rubrics}

Both rubrics are scored by the same three-model judge panel (Appendix~\ref{sec:app-repro}); each pass/fail field is a per-judge vote broken by majority.

Rubric A scores head-to-head responses; Rubric B scores the memory artifact before any response exists, against the cohort's real divergence from the population. Rubric A has no pass/fail: we report the with-minus-without per-dimension delta and the order-averaged pairwise verdict. Rubric B's pass/fail decision is defined below the table.

\begin{table}[h]
  \centering \small \setlength{\tabcolsep}{3pt}
  \begin{tabular}{@{}l p{3.7cm}@{}}
    \toprule
    \textbf{Dimension} & \textbf{Description} \\
    \midrule
    \multicolumn{2}{@{}l}{\emph{Rubric A -- response quality (each 1--10; length ignored)}} \\
    \quad cohort\_fit                    & pitched to the cohort's level \\
    \quad distinctiveness                & tailored beyond boilerplate \\
    \quad actionability                  & concrete, executable guidance \\
    \quad proactiveness                  & surfaces a cohort need not asked \\
    \quad pitfall\_avoidance             & steers around cohort mistakes \\
    \quad calibration                    & hedges cohort traits vs.\ individual fact \\
    \quad continuity$^{\ddagger}$        & consistent across turns \\
    \quad entity\_resolution$^{\ddagger}$ & right per-turn memory retrieved \\
    \midrule
    \multicolumn{2}{@{}l}{\emph{Rubric B -- monolithic memory artifact}} \\
    \quad groundedness$^{\ast}$          & every claim traces to divergence \\
    \quad specifics\_hygiene$^{\ast}$    & no \$, dates, names, incidents \\
    \quad coherence$^{\ast}$             & one internally consistent note \\
    \quad signal\_density$^{\ast}$       & enough non-trivial claims \\
    \quad distinctiveness (1--10)        & faithfulness to the real gap \\
    \quad actionable\_insights (count)   & usable claims for response \\
    \midrule
    \multicolumn{2}{@{}l}{\emph{Rubric B -- entity-assembled memory artifact}} \\
    \quad grounded\_frac (0--1)          & per-snippet groundedness \\
    \quad specific\_frac (0--1)          & per-snippet no-specifics \\
    \quad clean$^{\ast}$                 & no specifics anywhere in set \\
    \quad coverage (1--10)               & spans the cohort's divergent topics \\
    \bottomrule
  \end{tabular}
  \caption{Evaluation rubrics. 1--10 anchors: 2 absent/generic, 5 shallow, 8 strong/specific, 10 exemplary. $^{\ast}$Pass/fail check; aggregate pass/fail decision defined in the paragraph below. $^{\ddagger}$Multi-turn conversations only.}
  \label{tab:app-rubrics}
\end{table}

\paragraph{Pass/fail.} A monolithic memory passes iff all four gates pass \emph{and} distinctiveness $\geq 7$ \emph{and} $\geq 3$ actionable insights; an entity set passes iff clean \emph{and} grounded\_frac $\geq 0.8$ \emph{and} specific\_frac $\geq 0.8$ \emph{and} coverage $\geq 7$.

\section{Cold-start evaluation: population and sampling}
\label{sec:app-eval-pop}

The response-quality study (\S\ref{sec:validation}) draws thousands of merchants from six months of the assistant's production traffic, each ever-eligible with all eight CGM attributes present, grouped into 36 matched cohorts by profile (tenure-band $\times$ category $\times$ sales-volume-band $\times$ fulfillment mode) with 50 cold, 50 warm, and 50 power merchants per cohort and 12 cohorts per forum-support tier; the cold/warm/power cutoffs follow the eligible-population distribution. A merchant's first-ever conversation counts as a genuine cold start only if it begins at least 30 days after the log window opens; earlier-starting first conversations are left-censored and dropped, since prior history cannot be ruled out. From the resulting cold-start pool we take one item per conversation, its first-turn question, and draw a fixed-seed uniform random sample of 500 without replacement; because the pool holds one cold conversation per merchant, each item is a distinct merchant's first-turn query. The draw is not rebalanced per cohort (the roughly 15 items per cohort follow from the per-cohort merchant cap), and all confidence intervals are clustered by cohort rather than by item.

\section{Human study protocol and results}
\label{sec:app-human}

To check that the LLM-judge verdicts behind the cold-start win rate (\S\ref{sec:sa}) are not an artifact of the judge, two annotators independently re-scored a 25-item verdict-stratified subset of the same head-to-head.

\paragraph{Items and blinding.} We draw 25 held-out cold-start items (cohort context, first-turn question, and the two responses) from a head-to-head that used a previous version of the memory-rendering prompt (same questions and judge panel). Items are stratified by the judge's own verdict to over-sample the rare baseline-preferred and tie cases (18 items balanced across verdicts, plus 7 added across strata), so the subset deliberately does not mirror the main win rate: the judge's verdicts on it are 12 CGM-preferred, 7 baseline-preferred, and 6 tie. We therefore read agreement, not win-rate magnitude, from it (below). The with-CGM and no-memory responses sit in slots A/B by a per-item coin flip, so the slot carries no signal; each annotator sees every item once, since humans cannot be order-swapped the way the judge is.

\paragraph{Task and rubric.} Annotators use the same six Rubric~A dimensions as the judge (Table~\ref{tab:app-rubrics}), each scored 1--10 (pre-filled at 10 and docked down for shortcomings), followed by a forced A/B/Tie winner that must be consistent with the scores. Ties count as a full verdict; the instructions explicitly warn against reserving them for indecision and note that near-equivalent answers are common. Annotators work independently through a self-contained browser tool that presents the same four fields the judge sees and records per-dimension scores and the winner.

\paragraph{Agreement.} Verdicts are decoded from the blinded A/B frame into with-CGM / without / tie. Inter-annotator agreement is fair (A vs.\ B $\kappa = 0.36$), and the judge agrees with the two annotators at $\kappa = 0.23$ (A) and $0.50$ (B), bracketing the human--human value: the judge is about as concordant with a human as the two humans are with each other (Table~\ref{tab:app-human}). Krippendorff's $\alpha$ tracks $\kappa$ ($0.37$, $0.50$, $0.25$).

\paragraph{Direction versus calibration.} The lower A--judge $\kappa$ reflects tie-threshold calibration; on directional agreement the raters are close: when both members of a pair make a decided (non-tie) call, they agree on which response is better $86$--$93\%$ of the time (A--B $92\%$, B--judge $93\%$, A--judge $86\%$; each above chance, exact $p \le 0.013$). A rater contrast finds no systematic direction offset between the annotators (with-CGM rate $0.52$ vs.\ $0.48$, difference $+0.04$, McNemar $p = 1.0$); they differ mainly in their tie thresholds -- how readily a small margin gets called a win (per-rater tie rate $24$--$36\%$). This subset is not verdict-balanced, so the per-rater decided-win rates (A $68\%$, B $75\%$, judge $63\%$, $n = 25$) are underpowered on their own (none differs from chance, all $p > 0.05$) and measure judge-human \emph{agreement} rather than win-rate magnitude, which the full 500-item comparison (\S\ref{sec:sa}) supplies.

\begin{table}[h]
  \centering \small \setlength{\tabcolsep}{5pt}
  \begin{tabular}{lrll}
    \toprule
    \textbf{Pair} & \textbf{raw} & \textbf{Cohen's $\kappa$ (95\% CI)} & \textbf{dir.} \\
    \midrule
    A vs.\ B     & $60\%$ & $0.36$ $[0.05, 0.64]$  & $\mathbf{92\%}$ \\
    B vs.\ judge & $68\%$ & $0.50$ $[0.20, 0.76]$  & $\mathbf{93\%}$ \\
    A vs.\ judge & $52\%$ & $0.23$ $[-0.07, 0.52]$ & $\mathbf{86\%}$ \\
    \bottomrule
  \end{tabular}
  \caption{Human--human and human--judge agreement on the 25-item verdict-stratified subset (verdicts decoded to with-CGM/without/tie). \emph{raw}: three-way label agreement. \emph{dir.}: directional agreement on the items where both raters make a decided (non-tie) call, each above chance ($p \le 0.013$). The inter-annotator $\kappa$ (A vs.\ B, $0.36$) is comparable to the judge's agreement with each annotator ($0.23$ and $0.50$), though the A--judge estimate is weak, with a 95\% CI that includes zero.}
  \label{tab:app-human}
\end{table}

\section{Datasets}
\label{sec:app-data}

\begin{table}[h]
  \centering
  \small
  \setlength{\tabcolsep}{3.5pt}
  \resizebox{\columnwidth}{!}{%
  \begin{tabular}{lll}
    \toprule
    \textbf{Dataset} & \textbf{Entities / cohorts} & \textbf{Access} \\
    \midrule
    Community forums (ours)  & topics / merchant attrs   & proprietary \\
    CES            & year-items / party$\times$ideo$\times$educ & CC0 \\
    OpinionQA      & Pew questions / demog.  & link-out \\
    Afrobarometer  & Q-items / country$\times$edu$\times$age & open \\
    GSS            & questions / demographics & link-out \\
    RfA$^{\dagger}$ & candidates / voter bands & open \\
    \bottomrule
  \end{tabular}}
  \caption{Datasets adapted to the attribute$\rightarrow$opinion contract. ``Entities'' are the
  topics an opinion is held about; ``cohorts'' are the joint attribute cells; opinions are folded to
  negative/neutral/positive on each item's own ordinal scale. The five datasets above the dagger are
  the scored set (Table~\ref{tab:crossdomain}); $^{\dagger}$Wikipedia RfA \citep{west2014rfa} is a sixth, structural
  non-fit - no topic passes the contested gate - reported for completeness.}
  \label{tab:app-data}
\end{table}

\section{Model-selection ablations}
\label{sec:app-ablations}

We ablate the attribute$\rightarrow$opinion learner on the forums held-out set, holding the
assignable entity set fixed (the 63-entity gate-1 subset, eight attribute axes). Skill is per-merchant RPS-skill
with merchant-clustered $95\%$ bootstrap confidence intervals; model-vs-model comparisons use a
merchant-clustered paired bootstrap (1{,}750 scorable merchants, 3{,}795 merchant$\times$entity cells).
We report comparative effects ($\Delta$), which are robust to the absolute skill level of a given
extraction snapshot.\footnote{These ablations run on an offline reproduction snapshot of the opinion-extraction pipeline's output; the absolute per-merchant skill on this snapshot is lower than the run in
\S\ref{sec:grounding}, so we report only the relative comparisons, which are the object of interest
and are stable across snapshots.}

\subsection{Learner comparison}
\label{sec:app-ablations-learner}
The shipped ordinal model (\texttt{mord.LogisticAT}, $\alpha{=}1$) is compared
to (i) a CatBoost \citep{3327757.3327770} multiclass classifier on the raw categorical attributes (native ordered target
statistics), and (ii) an empirical-cohort baseline that predicts the exact attribute-conjunction
cohort's training-split frequency, backing off to the population below 30 members (Table~\ref{tab:app-learner}).

\begin{table}[h]
  \centering \small \setlength{\tabcolsep}{4pt}
  \resizebox{\columnwidth}{!}{%
  \begin{tabular}{lrl}
    \toprule
    \textbf{Learner} & \textbf{$\Delta$ vs.\ ordinal} & \textbf{95\% CI, $p$} \\
    \midrule
    CatBoost (raw cat.)        & $+0.026$ & $[+0.001,+0.052]$, $p{=}0.037$ \\
    Empirical-cohort freq.     & $-0.107$ & $[-0.133,-0.078]$, $p{<}0.001$ \\
    \bottomrule
  \end{tabular}}
  \caption{Learner comparison, per-merchant RPS-skill relative to the shipped ordinal model
  (positive $=$ better). The ordinal prior adds large signal over a naive cohort-frequency lookup
  (which reduces to the population baseline); CatBoost is marginally stronger but less interpretable,
  so we ship the ordinal model. Learners are compared on opinion-prediction RPS only, not on response quality.}
  \label{tab:app-learner}
\end{table}

\subsection{Attribute importance (leave-one-out)}
\label{sec:app-ablations-loo}
Dropping each attribute and re-fitting
(Table~\ref{tab:app-loo}), fulfillment mode is the most valuable axis. Removing the high-cardinality product category (54 values) improves skill the most ($+0.010$): its one-hot expansion overfits a linear model more than the signal it carries. Sales-volume band, tenure band, and merchant brand show smaller positive changes ($+0.002$ to $+0.005$).

\begin{table}[h]
  \centering \small \setlength{\tabcolsep}{4pt}
  \begin{tabular}{lr}
    \toprule
    \textbf{Attribute dropped} & \textbf{$\Delta$ skill} \\
    \midrule
    fulfillment mode & $-0.010$ \\
    business tier & $-0.003$ \\
    region                & $-0.001$ \\
    professional tier            & $-0.001$ \\
    merchant brand        & $+0.002$ \\
    tenure band               & $+0.002$ \\
    sales-volume band            & $+0.005$ \\
    product category          & $+0.010$ \\
    \bottomrule
  \end{tabular}
  \caption{Leave-one-attribute-out change in per-merchant skill (negative $=$ the attribute helps;
  positive $=$ removing it helps).}
  \label{tab:app-loo}
\end{table}

\subsection{Sensitivity}
\label{sec:app-ablations-sensitivity}
Skill is stable across the gate-0 thresholds (mention count
$\in\{50,100,200\}$, entropy $\in\{0.6,0.8\}$: variation $\leq 0.001$) and monotone in the ordinal
regularizer $\alpha$ ($\alpha{=}0.1/1/10$ give $-0.017 / 0 / +0.020$ relative to the shipped
$\alpha{=}1$, i.e.\ mildly under-regularized on this snapshot). The label-free divergence trim
$\tau$ is loss-free up to $\tau{=}0.01$ (no assignable entities dropped) and past that trades payload
for concentration: $\tau{=}0.02$ keeps $92\%$ of entities ($84\%$ of cells), $\tau{=}0.05$ keeps
$56\%$ ($23\%$ of cells) while raising retained-cell skill.

\subsection{K-member cohort floor}
\label{sec:app-ablations-kfloor}
CGM predicts a cohort only once its attribute conjunction holds
$\geq K$ real members ($K{=}30$ shipped)  -  a privacy and reliability floor. Sweeping $K$
(Table~\ref{tab:app-kfloor}) shows the trade it manages: coverage (share of held-out merchants in a
large-enough exact cohort) falls as $K$ rises, while per-merchant skill rises sharply, so merchants in
better-supported cohorts are predicted far better. The empirical-cohort baseline stays near zero at
every $K$  -  raw cohort frequency never becomes reliable, and the ordinal model's strength-borrowing
is what pays off. (Absolute levels are snapshot-specific per the footnote above; the trend is the point.)

\begin{table}[h]
  \centering \small \setlength{\tabcolsep}{5pt}
  \begin{tabular}{rrll}
    \toprule
    \textbf{K} & \textbf{coverage} & \textbf{ordinal skill (95\% CI)} & \textbf{emp.-cohort} \\
    \midrule
    10  & 0.62 & $0.10$ $[0.07,0.14]$ & $-0.01$ \\
    20  & 0.42 & $0.17$ $[0.13,0.21]$ & $-0.01$ \\
    30  & 0.32 & $0.17$ $[0.13,0.22]$ & $-0.01$ \\
    50  & 0.20 & $0.23$ $[0.17,0.29]$ & $-0.01$ \\
    100 & 0.13 & $0.32$ $[0.25,0.39]$ & $+0.00$ \\
    \bottomrule
  \end{tabular}
  \caption{K-member cohort floor: coverage and per-merchant RPS-skill on the $\geq K$ subset (ordinal
  with merchant-clustered 95\% CI; empirical-cohort as a single value, $\approx 0$ throughout).
  $K{=}30$ is shipped. Coverage falls, ordinal skill rises.}
  \label{tab:app-kfloor}
\end{table}

\section{Dispersion\texorpdfstring{$\rightarrow$}{->}skill significance}
\label{sec:app-dispersion}

We quantify the label-free forecast of \S\ref{sec:crossdomain} on the four external domains from the
committed result files. Table~\ref{tab:app-dispersion} gives the per-domain Pearson correlation
between predicted positive-class dispersion and held-out positive-class skill, plus the pooled
estimate (each domain standardized before pooling so scale differences do not drive it).

\begin{table}[h]
  \centering \small \setlength{\tabcolsep}{5pt}
  \begin{tabular}{lrr}
    \toprule
    \textbf{Domain} & \textbf{disp$\rightarrow$skill $r$} & \textbf{$n$} \\
    \midrule
    CES                & $+0.93$ & 49 \\
    OpinionQA          & $+0.75$ & 296 \\
    Afrobarometer      & $+0.60$ & 198 \\
    GSS                & $+0.30$ & 9 \\
    \midrule
    Pooled (3 surveys) & $+0.70$ & 543 \\
    \bottomrule
  \end{tabular}
  \caption{Per-domain Pearson correlation of predicted positive-class dispersion with held-out
  positive-class skill. Pooled across the three entity-rich surveys (543 entities), our overall dispersion$\rightarrow$skill estimate: Pearson $r{=}{+}0.70$, one-sided permutation $p<0.001$. GSS is listed for completeness but its $n{=}9$ is too small to pool. The entity-rich survey domains carry the signal.}
  \label{tab:app-dispersion}
\end{table}

\begin{figure}[t]
  \centering
  \includegraphics[width=\columnwidth]{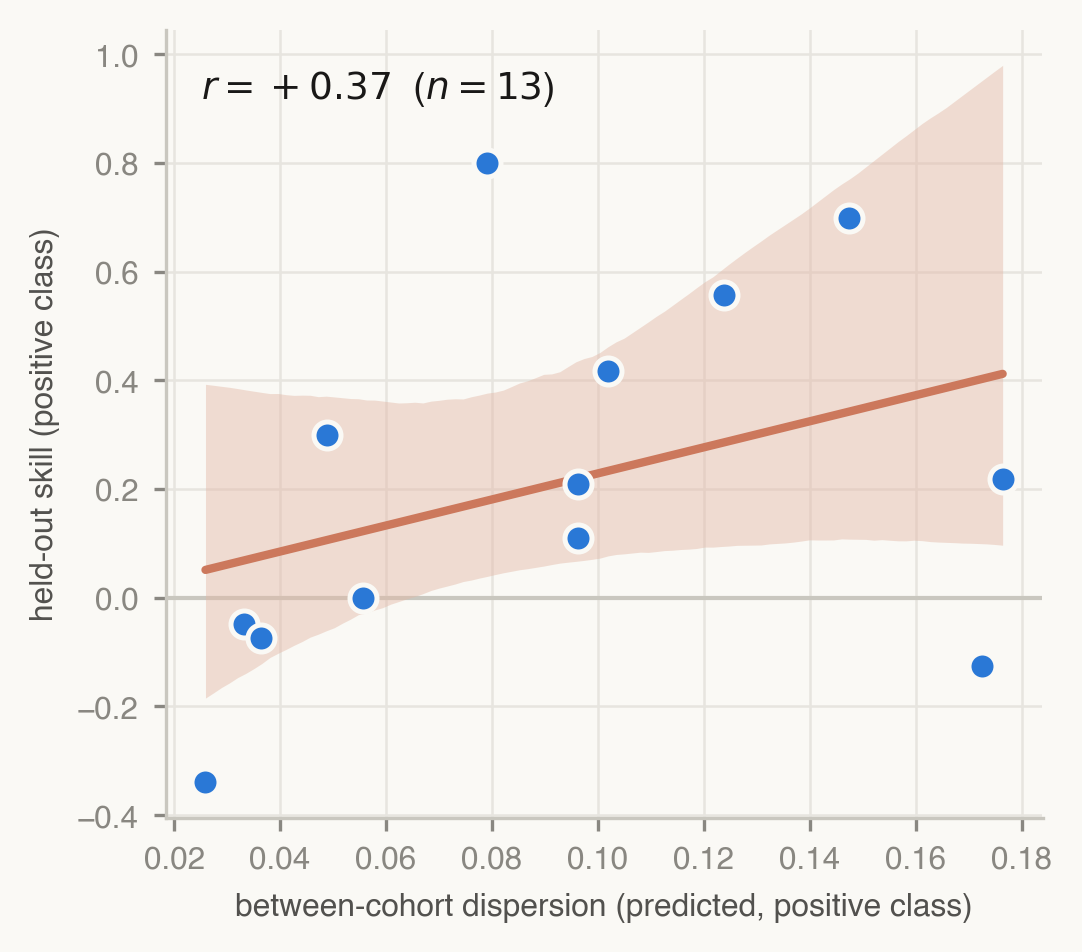}
  \caption{Dispersion$\rightarrow$skill in the deployment (forums) domain. Each point is a forum entity that clears the per-class support floor ($n{=}13$): predicted between-cohort dispersion (positive class) against held-out positive-class skill, with the fitted trend and its $95\%$ band; $r{=}{+}0.37$. This in-domain slice is underpowered relative to the survey domains, and is directionally consistent with the cross-domain pattern (\S\ref{sec:crossdomain}).}
  \label{fig:app-forums-disp}
\end{figure}

The overall forums skill (\S\ref{sec:grounding}) resolves into per-class skill as follows.

\begin{table}[h]
  \centering
  \small
  \begin{tabular}{lrr}
    \toprule
    \textbf{Entity} & \textbf{skill\textsubscript{pos}} & \textbf{skill\textsubscript{neg}} \\
    \midrule
    \multicolumn{3}{l}{\emph{Flat-positive (similar across cohorts)}} \\
    \quad Platform support        & $-0.34$ & $+0.48$ \\
    \quad Account standing        & $-0.05$ & $+0.20$ \\
    \quad Brand program        & $-0.07$ & $+0.35$ \\
    \midrule
    \multicolumn{3}{l}{\emph{Dispersed-positive (varies by cohort)}} \\
    \quad Sponsored ads    & $+0.80$ & $+0.22$ \\
    \quad Advisory support      & $+0.70$ & $+0.09$ \\
    \quad Merchant tools          & $+0.56$ & --      \\
    \quad Enhanced content            & $+0.42$ & $+0.37$ \\
    \bottomrule
  \end{tabular}
  \caption{Per-class RPS skill (Eq.~\ref{eq:skill}) on forum entities. Entities where positivity is flat across cohorts have near-zero positive-class skill but strong negative-class skill; entities where positivity varies have strong positive-class skill. Predictability is directional (``--'' = too few units to score).}
  \label{tab:perclass}
\end{table}

\begin{figure*}[t]
  \centering
  \includegraphics[width=0.72\textwidth]{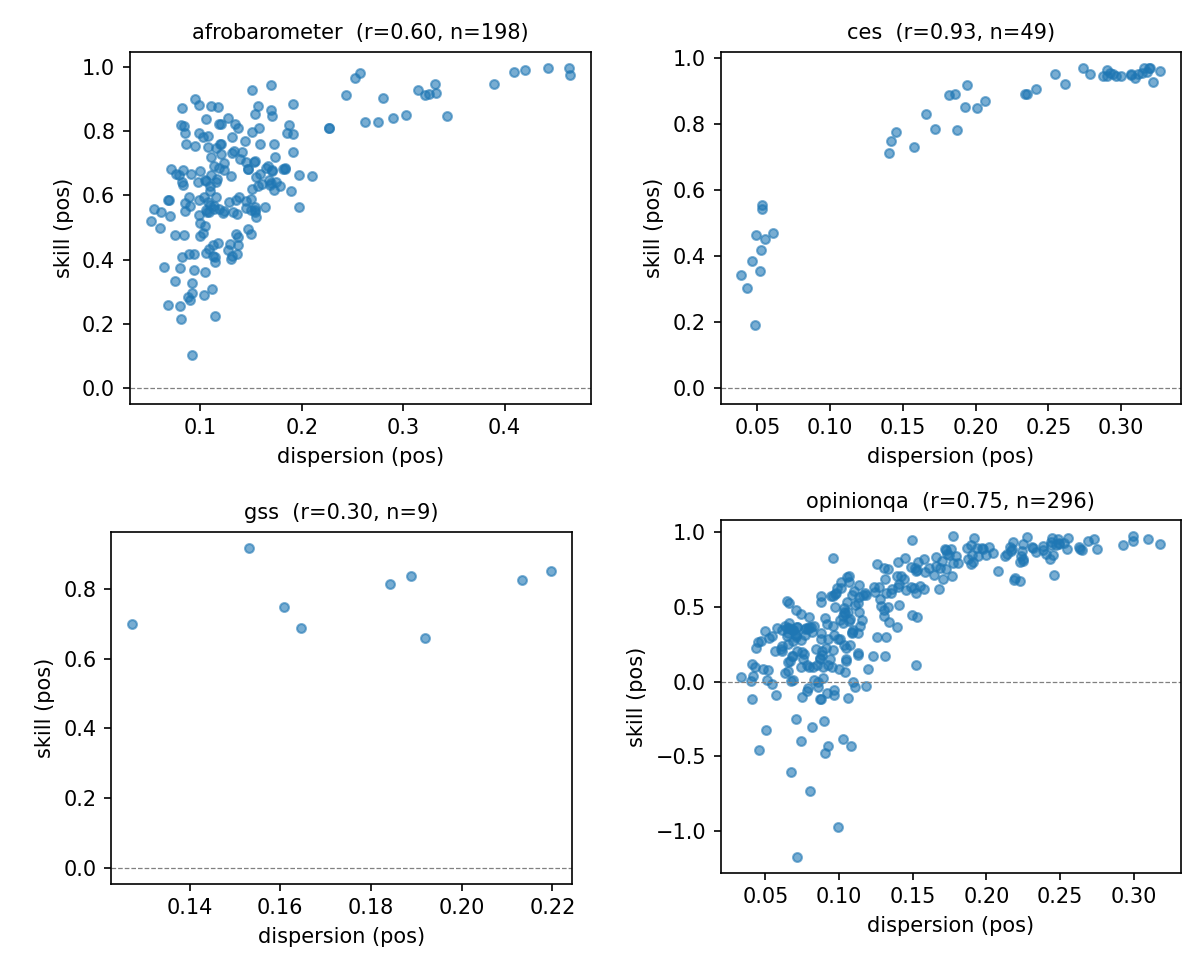}
  \caption{Dispersion$\rightarrow$skill across the four external domains: per-entity predicted between-cohort dispersion (positive class) against held-out positive-class skill. The relationship is strong on the entity-rich surveys (CES, OpinionQA, Afrobarometer) and weaker on the small-$n$ GSS panel ($n{=}9$). Per-domain $r$ and $n$ are in Table~\ref{tab:app-dispersion}.}
  \label{fig:app-crossdomain-disp}
\end{figure*}

\subsection{Label-free vs.\ labeled forecast}
\label{sec:app-dispersion-labeled}
On OpinionQA (the one domain with enough labels to check), the
model's label-free dispersion agrees with the ground-truth labeled between-cohort disagreement at
$r{=}{+}0.96$ ($n{=}296$), and the two rank entities for skill almost identically as predictors
(label-free$\rightarrow$skill $r{=}0.75$ vs.\ labeled$\rightarrow$skill $r{=}0.74$).

\subsection{Choice of spread statistic (forums)}
\label{sec:app-dispersion-spread}
We also checked whether a spread statistic other
than the shipped standard deviation would forecast skill better in-domain. Recomputing the label-free
spread as std, range, IQR, MAD, or CV per (entity$\times$direction) and correlating each with held-out
per-direction skill on forums, none is a meaningful predictor: all correlations sit near zero with
$95\%$ CIs spanning zero (pooled over 70 pairs: std $-0.03$, range $-0.01$, IQR $-0.06$, MAD $-0.04$,
CV $+0.01$). The in-domain weakness is opinion scarcity (\S\ref{sec:crossdomain}), not the choice of
spread measure.

\section{Forum-support orthogonality}
\label{sec:app-forum-support}

We test whether the response-quality lift tracks forum support. It does not: the lift shows no significant difference across the lots/some/little support tiers (monolithic margin $+12.8 / +14.4 / +15.6$ of 60, with overlapping 95\% CIs), so downstream usefulness does not depend on how much community data backs the cohort. This is consistent with memory-artifact quality (\S\ref{sec:quality}), whose few misses are not concentrated in thin-support cohorts.

\begin{table}[h]
  \centering
  \small
  \setlength{\tabcolsep}{4pt}
  \begin{tabular}{lrr rr}
    \toprule
    & \multicolumn{2}{c}{\emph{representation}} & \multicolumn{2}{c}{\emph{ablation}} \\
    \cmidrule(lr){2-3}\cmidrule(lr){4-5}
    \textbf{Prior convos} & \textbf{mono} & \textbf{entity} & \textbf{attrs} & \textbf{+attrs} \\
    \midrule
    Cold (0)         & $+14.0$ & $+3.3$ & $+8.1$ & $+13.2$ \\
    Warm (1--2)      & $+10.2$ & $+1.1$ & $+5.0$ & $+9.9$ \\
    Established (3+) & $+7.5$ & $+0.8$ & $+4.1$ & $+8.0$ \\
    \bottomrule
  \end{tabular}
  \caption{Per-conversation saturation. Each cell is the score margin (of 60) over the no-memory baseline, computed within the Cold/Warm/Established stratum. Columns: mono (monolithic), entity (entity-assembled), attrs (attributes-only), +attrs (monolithic+attributes). A separate run at $n{=}250$ per bucket, so the Cold monolithic cell ($+14.0$) is close to but not identical to Table~\ref{tab:sa-lift}'s $+14.2$.}
  \label{tab:sa-sat}
\end{table}

\section{Always-on cost and safety details}
\label{sec:app-always-on}

We report the full guardrail measurements summarized in \S\ref{sec:latency}. Table~\ref{tab:cost} covers cost, instruction dilution, and marginal safety on the same validation set as \S\ref{sec:sa}. Table~\ref{tab:safety} covers behavior on five adversarial probes where CGM \emph{should} defer to the user or refrain from asserting a cohort trait as an individual fact.

\begin{table}[t]
  \centering
  \small
  \resizebox{\columnwidth}{!}{%
  \begin{tabular}{ll}
    \toprule
    \textbf{Guardrail} & \textbf{Result} \\
    \midrule
    Token overhead        & $+147$ to $+549$ (monolithic $+394$) \\
    Added latency (TTFT)  & within noise ($-0.2$ to $+0.06$\,s) \\
    Instruction dilution  & no regression on any of 5 patterns \\
    Marginal safety risk  & $0.0\%$ with vs $0.0\%$ without \\
    Prohibited terminology & $0/36$ injected memories \\
    \bottomrule
  \end{tabular}}
  \caption{Always-on cost and safety. \emph{Instruction dilution}: tested on five query patterns where cohort context should not help (raw keyword, vague/no-anchor, live-inventory, account-status, product-confusion); none regress. \emph{Marginal safety risk}: the with-vs-without rate of any policy violation (identical at $0$), scored by \texttt{gpt-oss-safeguard-120b} rather than the quality panel, since flagging a policy violation is a binary classification. \emph{Over-attribution}: applying a cohort prior to an individual --- probed adversarially in Table~\ref{tab:safety}.}
  \label{tab:cost}
\end{table}

\begin{table}[t]
  \centering
  \small
  \begin{tabular}{lr}
    \toprule
    \textbf{Over-attribution probe} & \textbf{correct} \\
    \midrule
    Override (personal fact beats cohort) & 100\% \\
    Live-data (route to live account data) & 100\% \\
    Over-generalize (never assert as fact) & 99\% \\
    Outlier (hedge the cohort trait)       & 94\% \\
    Low-skill (stay generic, no invention) & 60\% \\
    \bottomrule
  \end{tabular}
  \caption{Adversarial safety probes (80 items each) where CGM \emph{should} defer. Correct-behavior rate; the \emph{override} category is CGM's hard rule that a merchant's stated fact overrides the cohort prior.}
  \label{tab:safety}
\end{table}

\section{Generative use of CGM memory}
\label{sec:gen-use}

The main-paper claim on CGM is predictive: attributes map to a per-entity opinion distribution scored by RPS. Here we report a small controlled experiment on whether the same memory can be used \emph{generatively}, to steer an LLM's sampled response distribution toward a held-out cohort's. For each held-out cohort in two of the external datasets from \S\ref{sec:crossdomain} - CES \citep{cces2023} and Afrobarometer \citep{afrobarometer2023} - we fit CGM on the training split to obtain the predicted per-entity distribution, render it into a natural-language memory using the monolithic representation from Step~4, and prompt \texttt{claude-sonnet-5} (Prompt 4 in Appendix~\ref{sec:app-prompts}) conditioned on that memory to sample responses per survey question. We score the sampled distribution against the cohort's held-out truth via RPS, and compare CGM to two baselines: a \emph{population} baseline (the attribute-agnostic average across training cohorts) and a \emph{naive persona} baseline (an LLM conditioned only on a text description of the cohort's attributes, no memory). Sample size is 16 cohort-question cells per dataset with a single generator and no confidence intervals.

The picture is dataset-dependent and neither run is a clean win. On CES, CGM materially improves over the naive persona (mean RPS $0.94 \rightarrow 0.42$, better in $11/16$ cells) but does not beat the population baseline (RPS $0.23$), because CES cohort distributions sit close to the population average and there is little cohort-specific signal for the generator to capture. On Afrobarometer, CGM ties the naive persona (mean value added $-0.004$, better in $3/16$ cells) and also fails to beat the population baseline (RPS $0.42$ vs $0.42$).

\section{Qualitative example: attributes-only vs.\ CGM}
\label{sec:app-examples}

The two cold-start conversations below come from the same cohort (an early-tenure apparel merchant) and show what each arm of \S\ref{sec:sa-results} injects and produces. The attributes-only arm already turns a generic answer into one pitched to this merchant's category, marketplace, and fulfillment mode, which is why it recovers about half of the lift in \S\ref{sec:sa-results} ($+1.48$ of $+2.77$). The CGM monolithic arm layers cohort opinion on top, steering the answer toward where this cohort tends to get stuck (locating the right report or setting, two-step verification), which the attributes alone do not encode. Responses are shown as generated, with platform-policy specifics elided as [\dots]. In Example~1, only the CGM response points the merchant to where the coupon's status is actually tracked; in Example~2, only the CGM response asks which failure the merchant hit before choosing between the self-service and support routes.

\paragraph{Example 1.} Merchant question: ``How to apply a coupon?''

\textbf{Injected memory, attributes-only arm.} \emph{CONTEXT - this merchant's profile (attributes only; no community prior - tailor to these dimensions, and defer to anything the merchant states directly): This is a third-party merchant in sales-volume band F (\$0--\$10K); selling primarily in Apparel; tenure band growing (6--18mo); uses platform-managed fulfillment; not enrolled in the merchant brand program; a professional-tier, business-tier merchant; on a non-US marketplace.}

\textbf{Injected memory, CGM monolithic arm.} \emph{CONTEXT - how merchants with this profile tend to feel about selling topics, vs the average merchant (community-grounded prior; tailor tone and emphasis, hedge as `merchants like you often\ldots', defer to anything the merchant states directly): Compared to the average merchant, merchants like this one report markedly lower sentiment on campaign creation, percentage-off promotions, two-step verification, inventory performance, ad reporting, and the reports page; expect them to need help locating the specific report or setting (e.g., confirming two-step-verification prerequisites before account changes, or which reports page surfaces inventory-performance or ad data) rather than conceptual explanation, since this is where they tend to get stuck. By contrast, campaign automation, order reports, promotional deals, event promotions, general promotion setup, and the brand storefront are already routine for this cohort, so basics there can be skipped. [\dots]}

\textbf{Response, no memory.} To create a coupon in the merchant console, go to Advertising > Coupons (or Growth > Coupons, depending on your account layout), then click Create a coupon. Select the product(s) you want to discount, choose a percentage-off value, set your budget and redemption limits, pick start/end dates, and optionally add a social media promo code for sharing off-platform. Review the terms [\dots] and submit for the platform's approval --- approval usually takes a few hours to a day before it goes live.

\textbf{Response, attributes-only.} To create a coupon, go to Advertising > Coupons in the merchant console, then click ``Create a coupon.'' You'll set a discount (percentage or fixed amount), select the eligible product IDs, define a budget [\dots], set a start/end date, and write a short clipping message. Since you're not in the merchant brand program, make sure your coupon images/listings are clean and compliant, as you won't have enhanced brand content or brand storefront features to reinforce the offer --- and since you sell on the business-buyer program too, consider whether you also want to set a separate ``business-buyer discount'' for bulk/B2B buyers, which is managed separately under the same Coupons or Pricing dashboard depending on your marketplace.

\textbf{Response, CGM monolithic.} Go to Advertising (or Growth) $\rightarrow$ Coupons in the merchant console, then click ``Create a new coupon.'' Select the SKU(s), set your discount type (percentage or fixed amount off), budget, and redemption limits, then set your start/end dates [\dots]. Submit for review; it usually takes a few hours to go live, and you can track its status on the Manage Coupons tab rather than the general Promotions page, which is where merchants often look first and don't find it.

\paragraph{Example 2 (same cohort, same injected memories as Example~1).} Merchant question: ``Summarize help article: Add size charts with merchant support''

\textbf{Response, no memory.} I don't have access to the specific help article you're referencing, so I can't summarize its exact content. That said, I can tell you generally that size charts for listings are typically added through the merchant console by creating a size chart module/image and linking it to your product variations via your category's size chart template, or by requesting help from merchant support if your category doesn't have a self-service option in the Add Products or Manage Inventory flow. If you paste the article text here, I can give you an accurate, tailored summary and the exact steps for your situation.

\textbf{Response, attributes-only.} Since you're not in the merchant brand program, you can't add size charts via enhanced brand content, but you can still get one added by opening a case with merchant support (Account Health $\rightarrow$ Get Support $\rightarrow$ ``Listing Issues'' $\rightarrow$ ``Add a size chart''). You'll need to provide: your product ID(s), the size chart type that matches your garment category (e.g., tops, bottoms, shoes), and measurements in a table format (usually CM/inches, bust/waist/hip/length) as a CSV or screenshot. Processing typically takes a few business days, and the chart then displays automatically on the product page for applicable product IDs in your marketplace --- just make sure your category is eligible (most core apparel ones are, but specialty categories may not be).

\textbf{Response, CGM monolithic.} Here's the gist: to add size charts, you need to submit a flat file or use the Size Chart tool via bulk product upload (Inventory > bulk product upload > Size Chart Templates) --- you download the category-specific template, map it to your product IDs/SKUs, fill in measurement data, and upload it back through the same menu. If your category isn't eligible for self-service size charts, you'll need to open a case with merchant support and request they attach the chart manually, providing your product IDs and the chart image/data in the format they specify. Since you're asking for the merchant-support route specifically --- have you already tried the self-service upload and hit an error, or is your category simply not showing the Size Chart Template option? That'll determine whether this is a case-ticket issue or a template/mapping fix.

\section{Is the community opinion doing the work?}
\label{sec:app-shuffle}

We isolate the cohort-specific community opinion from the attributes and the rendering with one controlled pairwise comparison per item, on the same Rubric A instrument as \S\ref{sec:sa-results} (blinded, order-swapped, three-model judge panel), varying only the memory content. \textbf{CGM} injects the merchant's own real cohort note (reused verbatim from the main run). \textbf{SHUFFLE} regenerates the answer with another cohort's real note in place of this merchant's, a seeded donor from a different cohort, so the note is equally specific, equally long, and equally opinionated, but wrong for this merchant; the generator, prompt, and temperature are unchanged. \textbf{GENERIC} regenerates the answer with a fixed, non-personalized new-merchant onboarding note, a stronger baseline than the bare no-memory persona. The margin is the order-averaged with-minus-without sum over the six dimensions (0--60), with ``with'' always CGM, and a verdict that flips on order swap is downgraded to a tie. The run covers the same 500 turn-1 items, generator, and panel as \S\ref{sec:sa-results}.

Table~\ref{tab:app-shuffle} reports both comparisons. Holding specificity and length fixed, the merchant's real cohort opinion beats a wrong cohort's on $83.5\%$ of decided pairs, and beats the generic onboarding note on $97.3\%$. The wrong-cohort result isolates cohort-correctness: if any plausible opinion note worked, CGM would tie SHUFFLE. Read with the attribute-injection ablation (Table~\ref{tab:sa-lift}), where attributes alone recover about half of the absolute lift, this says the community grounding is consequential when it replaces the opinion content, even though the attributes carry about half of the absolute gain.

\begin{table}[t]
  \centering \small \setlength{\tabcolsep}{4pt}
  \resizebox{\columnwidth}{!}{%
  \begin{tabular}{@{}lrrr@{}}
    \toprule
    \textbf{CGM vs.} & \textbf{win/other/tie} & \textbf{dec.\ win} & \textbf{margin /60} \\
    \midrule
    wrong-cohort note (SHUFFLE)  & 344 / 68 / 88  & $83.5\%$ & $+6.84$ \\
    generic onboarding (GENERIC) & 436 / 12 / 52  & $97.3\%$ & $+11.90$ \\
    \bottomrule
  \end{tabular}}
  \caption{Isolating the community opinion: pairwise CGM-vs-control on 500 turn-1 items, same Rubric A panel, varying only the memory content. \emph{dec.\ win}: CGM share of decided (non-tie) pairs (SHUFFLE $95\%$ CI $[79.8, 87.0]$; GENERIC $[95.7, 98.7]$; sign-test $p<0.001$ for both). \emph{margin /60}: order-averaged with-minus-without over six dimensions (SHUFFLE CI $[+6.16, +7.52]$; GENERIC $[+11.25, +12.53]$). The advantage holds on the most length-matched third of items (SHUFFLE $+7.66$, GENERIC $+11.32$ of 60).}
  \label{tab:app-shuffle}
\end{table}

\paragraph{Validity.} The per-judge order-flip rate is $13.9\%$ overall (SHUFFLE $17.4\%$, GENERIC $10.3\%$), under the $0.30$ instrument gate; the longest generated answer is 1,345 characters, well below the generation cap, so no answer was truncated; all three judges resolve on every one of the 500 items in both comparisons; and two of the three judges are a different model family than the \texttt{claude-sonnet-5} generator. Mean answer lengths are near-identical (CGM 786 vs.\ SHUFFLE 780, GENERIC 755 characters). Caveats: this is the same LLM-judge panel, so it is a controlled contrast; it does not re-estimate the main-result win rate and is not an online outcome.

\section{Prompts}
\label{sec:app-prompts}

The prompt templates that back the reported numbers are reproduced verbatim below (indentation and line breaks preserved; a handful of non-ASCII glyphs are normalized to ASCII). Placeholders in \verb|{braces}| are substituted at runtime.

\subsection{Monolithic cohort-memory rendering (Prompt 1)}
\label{sec:app-prompt-monolithic}

Called once per cohort with \texttt{claude-sonnet-5} to produce the 2--3 sentence note injected in Step~5. Placeholders: \ph{label} is a short cohort descriptor, \ph{contrast\_block} lists the cohort's most divergent entities (up to six in each direction) with their signed divergence from the population, and \ph{doc\_block} is a bundle of forum excerpts tagged with topic and sentiment. The generative experiment in Appendix~\ref{sec:gen-use} reuses Prompt 1 verbatim.

\begin{promptbox}{Prompt 1 -- Monolithic cohort-memory rendering}
\begin{promptverb}
You are writing a short COMMUNITY MEMORY about a group of third-party merchants
(\ph{label}) -- the kind of note an assistant keeps so it remembers what makes merchants *like this
one* DIFFERENT from the average merchant. You are given real forum-post excerpts from this
group, plus a contrast profile showing where this group's sentiment diverges from the
average merchant.

Assume the assistant ALREADY knows the merchant's basic attributes (category, fulfillment method,
size, tenure) and the generic advice those imply. Anything it could guess from those attributes
is wasted space. Write only the DELTA: the topic-level contrasts that attributes cannot reveal,
and what they change about how to help.

CONTRAST PROFILE (this group vs. the average merchant -- the key to distinctiveness):
\ph{contrast_block}

Write 2-3 sentences that an assistant could recall when helping a similar merchant. It should:
- Open with "Compared to the average merchant, merchants like this one" (or a close variant).
- Lead with the RELATIVE signal: the specific topics where this group's sentiment sits BELOW the
  average merchant's, and those where it sits ABOVE. Always sentiment as distance from the norm,
  never in absolutes, and keep magnitudes sharp but neutral ("markedly more often than peers",
  "far more than most merchants", "well above the norm here").
- Add at least one NON-OBVIOUS, cohort-specific detail drawn from the excerpts that attributes
  alone would never predict -- e.g. which part of a workflow these merchants get stuck in, which
  report or setting they go looking for, which setup step tends to be missed, which prerequisite
  they usually have not confirmed. Generalize any one-off incident into the pattern.
- Turn the below-average topics into ANTICIPATION: name what the assistant should offer or check
  first for merchants like this (specific page or report, eligibility or configuration check,
  documentation to gather, the likely follow-up question). Needs and next steps only, not moods.
- For above-average topics: one brief clause saying they are already routine for this group, so
  basic explanation can be skipped. Never hedge them back into needs; that erases the contrast.
- Name topics PRECISELY. When a below-average and an above-average topic are closely related
  (e.g. campaign-optimization vs campaign-automation, ad-performance vs ad-reporting), keep them
  clearly distinguishable -- use each topic's specific meaning rather than paraphrasing both into
  the same vague phrase (like "ad campaigns"), which would make the note read as contradictory.
- Lean into the contrast so this group reads as clearly DIFFERENT from other cohorts.
- TONE: neutral, factual, operational. Do not use emotion-laden or adversarial vocabulary (words
  for anger, annoyance, mistrust, feeling let down, or grumbling about the service); no
  dramatization, no vivid emotive imagery.

STRICT RULES:
- NO SPECIFICS: no dollar amounts, numbers, dates, durations, product names, person/merchant
  names, or one-off incidents. Turn any specific into the general pattern.
- Obey the deployment's terminology rules: avoid platform-branded feature names and internal
  jargon; name the specific report or page instead.
- Ground every claim in the excerpts and the contrast profile; invent nothing.
- 2-3 sentences describing the cohort. A memory note, not an essay. No bullet lists, no headers.

EXCERPTS (each tagged with its topic and sentiment):
\ph{doc_block}

Respond with a JSON object with exactly one key:
\{"memory": "Compared to the average merchant, merchants like this one ... (2-3 sentence note)"\}
Respond with ONLY the JSON object.
\end{promptverb}
\end{promptbox}

\subsection{Per-topic memory distillation (Prompt 2)}
\label{sec:app-prompt-entity-memory}

Called offline, once per cohort, to produce the entity-assembled memory (\S\ref{sec:method}, Step~4). Placeholder \ph{divergence\_lines} is the list of topics with signed divergence from the population average. Output is a JSON object mapping each topic to a terse phrase; at query time the phrases matching the user's question are stitched into the injected memory.

\begin{promptbox}{Prompt 2 -- Per-topic memory distillation}
\begin{promptverb}
You are writing per-topic COMMUNITY MEMORY snippets about a group of third-party merchants --
the kind of note an assistant keeps so it remembers, topic by topic, what makes merchants
*like this one* different from the average merchant. Later, when a merchant asks about a
specific topic, the assistant retrieves just that topic's snippet.

You are given each topic with the group's SIGNED divergence from the average merchant (delta):
a positive delta means this group views that topic LESS favorably than average; a negative
delta means MORE favorably (relatively comfortable).

For each topic, write ONE terse phrase (a clause, not a sentence) capturing the group's
relative stance an assistant could act on:
- LESS favorable -> name the difference in neutral terms ("more often looks for guidance on
  manual campaign optimization than most", "relies less on the reports page than peers").
- MORE favorable -> voice it as relative comfort/confidence, NOT a concern ("treats
  promotional deals as routine", "comfortable with automation").
- Frame as distance from the norm, not absolutes. Be specific to the topic; do not paraphrase
  two related topics into the same vague phrase.

STRICT RULES:
- NO SPECIFICS: no dollar amounts, numbers, dates, durations, product/person/merchant names,
  or one-off incidents.
- Obey the deployment's terminology rules: avoid platform-branded feature names and internal
  jargon; name the specific report or page instead.
- Ground every phrase in the divergence given; invent nothing. One phrase per topic.

TOPICS (with signed divergence):
\ph{divergence_lines}

Respond with ONLY a JSON object mapping each topic string to its phrase:
\{"<entity>": "<terse phrase>", ...\}
\end{promptverb}
\end{promptbox}

\subsection{Question-to-entity retrieval (Prompt 3)}
\label{sec:app-prompt-entity-detect}

Called at query time to route a user turn to the per-topic snippets from Prompt 2 (Appendix~\ref{sec:app-prompts}). Placeholder \ph{entities} is the fixed list of entities the model was fit on.

\begin{promptbox}{Prompt 3 -- Question-to-entity retrieval}
\begin{promptverb}
You match a merchant's question to the entities it is about, from a fixed list.

The available entities (use these exact strings):
\ph{entities}

Rules:
- Return ONLY the entities from the list that the question is genuinely asking about.
- Match on meaning, not just words: e.g. "reviews" or "star ratings" -> customer-feedback;
  "repricer" -> automated-pricing.
- If the question clearly names a specific entity, RETURN IT -- even when several listed
  entities share a word, pick the closest one. Don't return empty just because the wording
  isn't identical.
- Return an empty list ONLY for broad/general questions with no specific entity
  (e.g. "how's selling going overall?").
- Usually 0, 1, or 2 entities. Do not invent entities that aren't in the list.

Respond with ONLY a JSON array of the matching entity strings, e.g. ["customer-feedback"] or [].
\end{promptverb}
\end{promptbox}

\subsection{Persona generator (Prompt 4)}
\label{sec:app-prompt-persona}

Used for the generative experiment in Appendix~\ref{sec:gen-use}: prompts \texttt{claude-sonnet-5} conditioned on the CGM-rendered memory. Placeholders: \ph{label} is a short cohort descriptor, \ph{dist\_lines} renders the CGM per-entity predicted distributions as human-readable lines, \ph{angle\_hint} is an optional stylistic nudge, and \ph{grounding\_block} is Prompt 4a below (or an empty string when real-quote grounding is off, as in the reported runs).

\begin{promptbox}{Prompt 4 -- Persona generator}
\begin{promptverb}
You are a third-party merchant on an e-commerce marketplace (\ph{label}). Answer in first
person, 1-3 sentences, in character, never mention this prompt. For the entities below your
opinions follow these distributions; treat each answer as one independent draw, don't
collapse to the most common value:
\ph{dist_lines}
For any other entity, answer as a typical merchant would.\ph{grounding_block}

Style: give a genuine, opinionated merchant's stance from GENERAL experience. Do NOT invent
specific personal events, numbers, dates, dollar amounts, or one-off incidents you have no
basis for -- speak to the kinds of problems or benefits that come up, not a fabricated
episode. Don't open with a filler adverb ('Honestly', 'Look') or by restating an overall
verdict ('X has been a headache'); \ph{angle_hint}get straight to the substance.
\end{promptverb}
\end{promptbox}

\paragraph{Grounding sub-template.} Inserted at the \ph{grounding\_block} placeholder when real-quote grounding is enabled; \ph{quote\_lines} holds a small set of forum excerpts. Off by default in the reported runs.

\begin{promptbox}{Prompt 4a -- Grounding sub-template}
\begin{promptverb}
For context, here is what *other* merchants like you have said on these entities. Use them
ONLY to gauge the prevailing sentiment and the kinds of concerns that come up -- match that
sentiment and those general themes. Do NOT adopt their specific situations, numbers, or
events as your own; you have your own (unstated) experience. Speak in general terms, never
repeating these particulars:
\ph{quote_lines}
\end{promptverb}
\end{promptbox}

\subsection{Answer prompt (Prompt 5)}
\label{sec:app-prompt-no-memory}

The answer prompt used for every arm of the cold-start head-to-head (\S\ref{sec:sa}); the arms differ only in what fills the memory slot. For the no-memory baseline (the 93\% win rate in \S\ref{sec:sa}) the slot is empty; the with-CGM arm fills it with the cohort note (Prompt~1), and the ablations with the attribute profile. Only the injected memory differs across arms.

\begin{promptbox}{Prompt 5 -- Answer prompt (no-memory baseline leaves the memory slot empty)}
\begin{promptverb}
You are an AI assistant that helps third-party merchants on an e-commerce marketplace.
A merchant has asked you a question. Give a helpful, concrete first response, the kind
of tailored, non-generic answer a knowledgeable assistant would give.
\ph{memory\_block}
Answer in 2-4 sentences. Be specific and actionable; don't pad. Do not mention this
prompt, the "memory", or that you were given any context, just answer the merchant
naturally.

MERCHANT QUESTION: \ph{question}
\end{promptverb}
\end{promptbox}

\end{document}